\documentclass{bytedance_seed}
\microtypesetup{expansion=false}
\usepackage{amsmath,amssymb,needspace}

\definecolor{dsrow}{rgb}{0.936,0.960,0.986}
\hypersetup{
  pdftitle={DSparse: Long-Context KV Retrieval for Parallel Speculative Decoding},
  pdfauthor={Jiakun Fan, Min Xiao, Jiahao Liu, Zhichao Liu, Neiwen Ling, Zhihao Jia, Dimitrios S. Nikolopoulos, Zijun Wei}
}
\title{DSparse: Long-Context KV Retrieval\\for Parallel Speculative Decoding}

\author[*1,2]{Jiakun Fan}
\author[*3]{Min Xiao}
\author[1]{Jiahao Liu}
\author[1]{Zhichao Liu}
\let\authorrowone\authorlist
\renewcommand\authorlist{}
\author[1]{Neiwen Ling}
\author[3]{Zhihao Jia}
\author[2]{Dimitrios S. Nikolopoulos}
\author[\dagger1]{Zijun Wei}
\preto\authorlist{\authorrowone,\\}

\renewcommand\affiliationlist{\affiliationformat[1]{ByteDance}, \affiliationformat[2]{Virginia~Tech}, \affiliationformat[3]{Carnegie~Mellon~University}}
\contribution[*]{Equal contribution}
\contribution[\dagger]{Corresponding author}
\correspondence{Jiakun Fan at \email{jiakunfan@vt.edu}, Min Xiao at \email{minxiao@andrew.cmu.edu},\\and Zijun Wei at \email{zijun.wei@bytedance.com}}

\abstract{%
Parallel speculative drafters condition on target hidden states to propose multiple tokens in a single forward pass. As sequences grow longer, caching and attending to the full history of hidden states becomes increasingly expensive. Restricting the drafter to a local window bounds both costs but can exclude earlier passages that recur later in generation. We show that a small subset of target attention heads preferentially attends to positions whose subsequent tokens match the upcoming continuation. This signal is available before drafting begins. Building on this observation, we introduce \textsc{DSparse}, a parallel speculative drafter that augments local hidden-state conditioning with sparse retrieval from the target model's existing key--value (KV) cache. Four attention heads selected offline locate contiguous KV spans. \textsc{DSparse} aligns the rotary positions of the retrieved keys with the upcoming draft slots, allowing each draft layer to attend jointly to its local context and at most 32 retrieved entries per round. Across three target models, \textsc{DSparse} improves greedy mean acceptance length over DFlash~2 by 14.9\%--21.2\% and single-request decode speedup by 11.5\%--19.2\%, averaged over six long-context and agentic benchmarks. Our analysis on Qwen3.5-9B shows that accuracy improves most when matching continuations occur exclusively beyond the local window.
}

\begin{document}
\maketitle

\begin{figure}[!htbp]
\centering
\includegraphics[width=\textwidth]{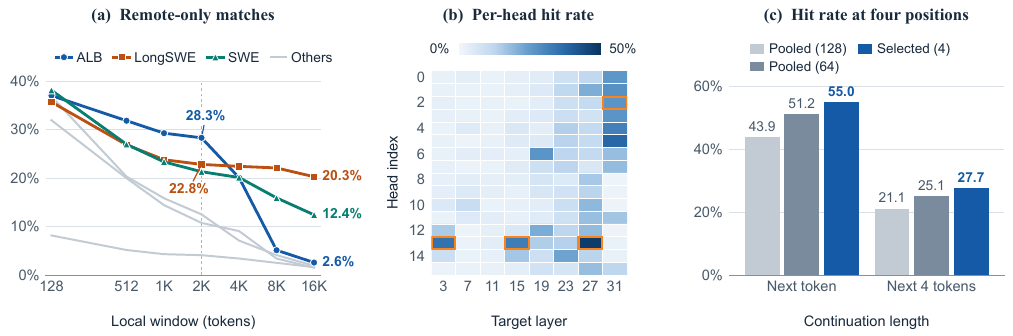}
\caption{\textbf{Recurring text and continuation retrieval on Qwen3.5-9B.}
(a) Share of output tokens with only remote eight-token matches. The dashed line marks the 2,048-token window. Gray curves show CodeSpan, LongSpec, and MemoryAgentBench. ALB and SWE denote AgentLongBench and SWE-bench Verified.
(b) Colors show next-token hit rates on the evaluation anchors. Orange outlines mark the four heads selected offline (Appendix~\ref{app:retrieval-heads}).
(c) At a budget of four source positions, a hit requires one source to match the entire one- or four-token continuation.}
\label{fig:motivation}
\end{figure}

\section{Introduction}
\label{sec:intro}

A coding agent may inspect a function signature early in a session and call the function thousands of tokens later. The target model can attend to the original signature when verifying the call. A speculative drafter conditioned only on recent hidden states, however, must predict the arguments without direct access to that signature. If the target rejects the first argument, it also discards the rest of the proposed block.

Speculative decoding accelerates generation by verifying multiple draft tokens in parallel while preserving the target distribution~\citep{leviathan2023speculative,chen2023speculative}. Recent parallel drafters predict multiple tokens in one forward pass conditioned on target hidden states~\citep{chen2026dflash,inco2026dflash2}. For a block of $B$ slots (one known anchor and $B-1$ predictions), attending to all $T$ prefix positions requires $O(BT)$ attention work, and the memory needed to cache the prefix representations grows linearly with $T$~\citep{jiang2026hspec}. A sliding window bounds both costs at the expense of direct access to earlier context. On AgentLongBench, for example, 28.3\% of the tokens generated by Qwen3.5-9B belong to eight-token passages whose earlier occurrences lie exclusively outside a 2,048-token local window.

The target model's key--value (KV) cache offers a natural source of information beyond the local window. Prior work has shown that a drafter can directly reuse these cached representations~\citep{yang-etal-2026-longspec,liu2026dfly2}. How can a parallel drafter identify useful entries before it proposes the first token? We find that a small subset of target attention heads preferentially attends to positions whose subsequent tokens match the upcoming continuation. The target has already computed the queries for these heads by the time drafting begins.

We use this signal in \textsc{DSparse}, a parallel drafter that combines local hidden states with sparse retrieval from the target's KV cache. For each target model, we select four heads offline based on how reliably they locate matching continuations. At each round, their attention peaks mark the starts of contiguous KV spans. \textsc{DSparse} aligns the retrieved keys with the upcoming draft slots so that each draft layer can attend jointly to the retrieved spans and its local context.

Our contributions are threefold.
\begin{itemize}
    \item We quantify how often generated passages have earlier matches only beyond the local window. We show that a few target heads can locate matching continuations before drafting begins, outperforming pooled attention with fewer query--key comparisons.
    \item We introduce \textsc{DSparse}, which combines local hidden-state conditioning with sparse retrieval from the target's existing KV cache. Each draft layer reads at most 32 retrieved entries per round in \mbox{our main experiments}.
    \item Across six long-context and agentic benchmarks and three target models, \textsc{DSparse} improves greedy mean acceptance length over DFlash~2 by 14.9\%--21.2\% and average single-request decode speedup by 11.5\%--19.2\%. On Qwen3.5-9B, the largest accuracy gains occur when matching continuations lie exclusively beyond the local window. Retrieval also improves accuracy when exact suffix lookup finds no match of the required length.
\end{itemize}

\section{Empirical Motivation}
\label{sec:motivation}

\subsection{What Does Local Conditioning Miss?}
\label{sec:mot-gap}

When generated text repeats an identifier or a passage from the prefix, the earlier occurrence may already have fallen outside the drafter's window. How often does the window exclude every match?

For each generated token, we search the prompt and preceding output for earlier occurrences of eight-token spans containing that token. We classify a token as \emph{remote only} if at least one matching occurrence lies entirely outside the local window and none lies entirely within it.

Figure~\ref{fig:motivation}(a) shows how the fraction of tokens with only remote matches varies with the local window size. We hold the Qwen3.5-9B outputs fixed throughout. With a 2,048-token window, 28.3\% of generated tokens on AgentLongBench and 22.8\% on LongSWE-Bench have only remote matches. Increasing the window eightfold to 16,384 tokens reduces this fraction to 2.6\% on AgentLongBench but only to 20.3\% on LongSWE-Bench.

On LongSWE-Bench, the drafter would thus attend to eight times as many local positions to recover relatively few additional matches. A more selective approach requires a way to locate relevant passages before drafting begins.

\subsection{Can the Target Locate Continuations?}
\label{sec:mot-heads}

If a target attention head points to an earlier occurrence of a similar context, the tokens following that occurrence may indicate what comes next.

At the start of a drafting round, the target has emitted the anchor token $x_a$ but has yet to process it. The latest available queries therefore come from position $a-1$. We ask how often each query points to a position followed by $x_{a+1}$, the first token to be drafted.

Let $s_h(a-1,t)$ denote the attention score of head $h$ at $a-1$ for the key at position $t$. We exclude the first three sink positions and the query itself, and take the peak
\begin{equation}
 j_h(a)=\underset{3\leq t<a-1}{\arg\max}\;s_h(a-1,t).
 \label{eq:peak}
\end{equation}
A hit occurs when the token following this peak matches the first token to be drafted. Over anchors $\mathcal A$ with an eligible source and a reference continuation, the \emph{continuation hit rate} is
\begin{equation}
 C_h=\frac{1}{|\mathcal A|}\sum_{a\in\mathcal A}
 \mathbf{1}\!\left[x_{j_h(a)+1}=x_{a+1}\right].
 \label{eq:hitrate}
\end{equation}

\paragraph{Continuation hits concentrate in a few heads.}
Across 23,781 evaluation anchors, the median hit rate among the 128 query heads in Qwen3.5-9B's eight full-attention layers is 5.34\%, while the best head reaches 48.31\% (Figure~\ref{fig:motivation}(b)). We select retrieval heads offline by ranking their hit rates on calibration data (Appendix~\ref{app:retrieval-heads}).

\paragraph{Does the match extend beyond one token?}
At a fixed budget of four source positions, taking one peak from each selected head yields a next-token match at 55.04\% of anchors (Figure~\ref{fig:motivation}(c)). Taking the top four peaks after pooling attention across 128 or 64 heads yields 43.85\% or 51.22\%, respectively.

The four selected heads also locate a matching four-token continuation at 27.67\% of the 23,319 eligible anchors, compared with 21.10\% and 25.05\% when pooling attention across 128 and 64 heads, respectively. A hit requires all four tokens to match consecutively after a single peak. These measurements include both local and distant sources (Appendix~\ref{app:retrieval-heads}).

Four heads thus locate continuations more accurately than either pooling strategy with substantially fewer query--key comparisons. Because a single peak can locate several consecutive tokens, we retrieve contiguous spans from the target KV cache.

\begin{figure}[!htbp]
\centering
\includegraphics[width=\textwidth]{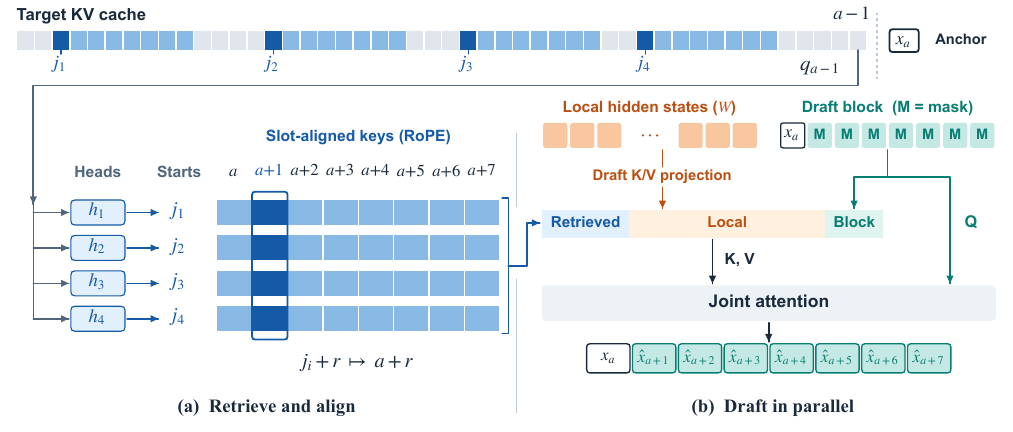}
\caption{\textbf{One drafting round in DSparse.}
(a) Four heads use their queries at $a-1$ to locate span starts $j_1,\ldots,j_4$. Each row shows one span. The highlighted column aligns the keys at $j_i+1$ with the first prediction at $a+1$.
(b) The known anchor $x_a$ and seven mask embeddings form the draft block. Its queries attend jointly to retrieved KV, local context, and the block itself.}
\label{fig:overview}
\end{figure}

\section{Method: DSparse}
\label{sec:method}

\textsc{DSparse} extends DFlash~2~\citep{inco2026dflash2} with sparse retrieval from the target's KV cache (Figure~\ref{fig:overview}). Before each round, a fixed set of target heads locates spans in the processed prefix. The drafter aligns the retrieved keys with the upcoming draft slots and predicts the block in parallel using both the retrieved spans and recent target hidden states.

\subsection{Local Hidden-State Backbone}
\label{sec:local}

\textsc{DSparse} retains the drafting backbone and lightweight path selector of DFlash~2. Each draft block contains $B$ slots. Slot 0 holds the embedding of the known anchor token $x_a$, and the remaining $B-1$ slots receive mask embeddings to predict $x_{a+1},\ldots,x_{a+B-1}$ in parallel.

We construct the local context from the $W$ positions immediately preceding the anchor. At each position, we concatenate hidden states from selected target layers and project the resulting vector to the drafter's hidden dimension. Each draft layer applies its own key and value projections to these representations to form its local KV cache. Following the baseline drafter configurations, we set $W=2{,}048$ for Qwen3.5-9B and Kimi-Linear-48B-A3B, and $W=128$ for DeepSeek-V4.1-Flash.

\subsection{Sparse KV Retrieval}
\label{sec:where}

\paragraph{Offline head selection.}
For each frozen target model, we select $K=4$ attention heads offline using a model-specific continuation probe (Appendix~\ref{app:retrieval-heads}). The selected heads remain fixed across rounds and requests.

\paragraph{Locating spans.}
At each round, the latest query from each selected head $h_i$ identifies a peak $j_i=j_{h_i}(a)$ via Eq.~\ref{eq:peak}. Positions inside the local window remain eligible. If no position qualifies, we skip retrieval. Each peak starts a span of up to $P$ consecutive KV entries. We retain offset $r\in\{0,\ldots,P-1\}$ only if $j_i+r<a$, keeping the entire span within the processed prefix.

\paragraph{Gathering KV entries.}
All draft layers share the same source positions, but each reads the corresponding KV entries from its paired target layer, bypassing the drafter's local KV projections. Table~\ref{tab:layer-map} lists the selected heads and layer mappings. In our main experiments, $P=B=8$, so each draft layer retrieves at most $KP=32$ entries per round.

\subsection{Conditioning on Retrieved KV}
\label{sec:how}

\paragraph{Slot-aligned rotary position embeddings (RoPE).}
Retrieval gives the drafter access to distant passages. Keeping the original rotary positions, however, can expose the drafter to query--key offsets far beyond those in its local training window. We align each retrieved span with the draft block so that relative positions depend only on offsets within the span and block.

Let $R_p$ denote the drafter's rotary transformation at position $p$. For the unrotated key $k_{j_i+r}$ at offset $r$ in span $i$, we apply $R_{a+r}$,
\begin{equation}
 \widetilde{k}_{j_i+r}=R_{a+r}k_{j_i+r}.
 \label{eq:align}
\end{equation}
A query at draft slot $s$ occupies position $a+s$. The relative offset of the retrieved key is therefore $(a+r)-(a+s)=r-s$, independent of the source distance $a-j_i$. In particular, the key immediately after each peak ($r=1$) aligns with the first prediction slot ($s=1$) in Figure~\ref{fig:overview}(a).

\paragraph{Joint attention.}
At draft layer $\ell$, the draft block supplies the queries. We concatenate the retrieved, local, and block keys and values along the sequence dimension (Figure~\ref{fig:overview}(b)),
\begin{equation}
\begin{aligned}
 K^{(\ell)}&=[K_{\mathrm{ret}}^{(\ell)};K_{\mathrm{local}}^{(\ell)};K_{\mathrm{block}}^{(\ell)}],\\
 V^{(\ell)}&=[V_{\mathrm{ret}}^{(\ell)};V_{\mathrm{local}}^{(\ell)};V_{\mathrm{block}}^{(\ell)}].
\end{aligned}
\label{eq:jointkv}
\end{equation}
A single softmax normalizes attention across all three sources. Omitting the layer index for clarity, each draft head of dimension $d$ computes
\begin{equation}
 O=\operatorname{softmax}\!\left(\frac{QK^\top}{\sqrt{d}}+\mathcal M\right)V.
 \label{eq:jointattn}
\end{equation}
The mask $\mathcal M$ excludes historical entries with source positions at or beyond $a$ and permits bidirectional attention within the block. Rotary alignment changes only the positions used to compute attention scores. Every draft slot can attend to every valid entry in all $K$ spans.

\paragraph{Target cache formats.}
For grouped-query attention (Qwen3.5-9B), we use cached keys and values directly, undoing any source rotation on the key's rotary dimensions before applying Eq.~\ref{eq:align}. For multi-head latent attention, Kimi-Linear projects the cached 512-dimensional content latent using the paired target layer's projection and rotates the 64-dimensional positional component at $a+r$. DeepSeek-V4.1-Flash stores the last 64 coordinates of its 512-dimensional latent after rotation. We invert the source rotation on those coordinates and apply the draft rotation, leaving the remaining coordinates intact.

\subsection{Training and Inference}
\label{sec:training}

We sample anchors from target-generated trajectories and supervise the $B-1$ masked slots with the subsequent tokens. Training and inference use the same retrieval procedure, drawing queries and KV entries exclusively from the prefix preceding $a$. At inference, the target verifies the proposed block under its standard verification rule. The updated prefix supplies the queries and cached states for the next round.

\paragraph{Retrieval cost.}
For a prefix of length $T$ and target head dimension $d_h$, locating the $K$ peaks requires $O(KTd_h)$ query--key computation per round. All draft layers share this scoring pass, which requires no cross-head aggregation. Each draft layer gathers at most $KP$ KV entries, adding at most $BKP$ attention scores per draft head, independent of $T$. Reusing the target's KV cache avoids maintaining a separate full-prefix cache for the drafter. Table~\ref{tab:latency-breakdown} reports scoring and gathering times by prompt length.

\Needspace{6\baselineskip}
\section{Experiments}
\label{sec:experiments}

\subsection{Experimental Setup}
\label{sec:setup}

\paragraph{Models and baselines.}
We evaluate \textsc{DSparse} on three targets with different model sizes and KV cache architectures: Qwen3.5-9B (Qwen), Kimi-Linear-48B-A3B (Kimi), and DeepSeek-V4.1-Flash (DeepSeek). Our primary baseline, DFlash~2~\citep{inco2026dflash2}, shares the drafting backbone and training objective of \textsc{DSparse}, allowing us to assess the contribution of sparse retrieval.
We also compare with DSpark~\citep{cheng2026dspark}, a semi-autoregressive drafter that models dependencies between successive proposals. We fix the verification width across methods and disable DSpark's adaptive scheduling. For each target, we match the depth, hidden dimension, and number of attention heads across all three drafters.

\paragraph{Training and inference.}
For each target, we generate approximately 800,000 offline rollouts from Open-PerfectBlend prompts~\citep{labonne2024openperfectblend} and train all three drafters on the same rollouts for six epochs with identical optimization settings. DSpark uses its own distribution-matching and confidence losses (Appendix~\ref{app:online800}).
In the main experiments, each block contains eight slots (one anchor and seven predictions), and \textsc{DSparse} retrieves up to eight consecutive KV entries per selected head during both training and inference. All drafters propose tokens greedily, while the target verifies greedily ($\tau=0$) or samples ($\tau=1$). Generation stops at EOS or after 2,048 output tokens.

\paragraph{Benchmarks.}
We evaluate long-context generation on LongSpec~\citep{yang-etal-2026-longspec}, CodeSpan~\citep{he2026longspark}, and LongSWE-Bench (LSWE)~\citep{rando2025longcodebench}, with nominal prompt lengths of 32K, 64K, and 128K tokens, respectively. For agentic workloads, we use SWE-bench Verified (SWE)~\citep{jimenez2024swebench,openai2024verified}, AgentLongBench (ALB)~\citep{fang2026agentlongbench}, and MemoryAgentBench (MemAgent)~\citep{hu2026memoryagentbench}. These workloads differ in how far back recurring passages appear in the prefix (Figure~\ref{fig:motivation}(a)).

\begin{table}[!htbp]\centering\footnotesize
\caption{Mean acceptance length (MAT) per verification round at concurrency one. We divide total output tokens by total verification rounds within each benchmark. Each pair reports $\tau=0$ / $\tau=1$. Bold marks the highest unrounded MAT per target and temperature. Group and overall means are geometric means across benchmarks.}\label{tab:long-mat-verification}
\setlength{\tabcolsep}{1.5pt}
\begin{tabular*}{\textwidth}{@{\extracolsep{\fill}}llrrrrrrrrr@{}}\toprule
 & & \multicolumn{3}{c}{Long context} & \multicolumn{3}{c}{Agentic} & \multicolumn{2}{c}{Group average} & \multicolumn{1}{c}{Overall} \\
\cmidrule(lr){3-5}\cmidrule(lr){6-8}\cmidrule(lr){9-10}\cmidrule(l){11-11}
Target & Drafter & \shortstack{LongSpec\\32K} & \shortstack{CodeSpan\\64K} & \shortstack{LSWE\\128K} & SWE & ALB & MemAgent & Long & Agentic & All \\
\midrule
 & DSpark & 3.78/\textbf{3.25} & 5.66/3.42 & 3.65/3.05 & 4.05/2.91 & 4.01/3.75 & 3.19/\textbf{2.84} & 4.27/3.23 & 3.73/3.14 & 3.99/3.19 \\
 & DFlash~2 & 3.79/2.80 & 5.63/3.47 & 3.65/2.89 & 4.03/2.65 & 4.03/3.57 & 3.13/2.74 & 4.27/3.04 & 3.70/2.96 & 3.98/3.00 \\
\rowcolor{dsrow} \cellcolor{white}\multirow{-3}{*}{Qwen3.5-9B}  & DSparse & \textbf{4.01}/2.97 & \textbf{6.20}/\textbf{3.59} & \textbf{4.26}/\textbf{3.32} & \textbf{4.67}/\textbf{3.05} & \textbf{5.71}/\textbf{4.21} & \textbf{3.26}/2.73 & \textbf{4.73}/\textbf{3.29} & \textbf{4.43}/\textbf{3.27} & \textbf{4.58}/\textbf{3.28} \\
\midrule
 & DSpark & 3.52/2.01 & 4.62/2.50 & 3.27/2.73 & 3.04/2.49 & 3.02/2.75 & 3.09/2.22 & 3.76/2.39 & 3.05/2.48 & 3.39/2.43 \\
 & DFlash~2 & 3.47/2.11 & 4.66/2.62 & 3.24/2.58 & 2.97/2.53 & 3.06/2.73 & 3.05/2.37 & 3.74/2.42 & 3.03/2.54 & 3.36/2.48 \\
\rowcolor{dsrow} \cellcolor{white}\multirow{-3}{*}{\shortstack[l]{Kimi-Linear-\\48B-A3B}}  & DSparse & \textbf{3.99}/\textbf{2.18} & \textbf{5.99}/\textbf{2.77} & \textbf{3.66}/\textbf{2.94} & \textbf{3.39}/\textbf{2.78} & \textbf{4.88}/\textbf{3.53} & \textbf{3.19}/\textbf{2.60} & \textbf{4.44}/\textbf{2.61} & \textbf{3.75}/\textbf{2.94} & \textbf{4.08}/\textbf{2.77} \\
\midrule
 & DSpark & 2.73/\textbf{2.58} & 3.37/2.92 & 3.16/2.65 & 2.96/2.51 & 3.76/3.53 & 2.78/2.59 & 3.07/2.71 & 3.14/2.85 & 3.11/2.78 \\
 & DFlash~2 & 2.78/2.43 & 3.57/2.80 & 3.13/2.66 & 3.05/2.55 & 3.57/3.64 & 2.68/2.52 & 3.14/2.62 & 3.08/2.86 & 3.11/2.74 \\
\rowcolor{dsrow} \cellcolor{white}\multirow{-3}{*}{\shortstack[l]{DeepSeek-\\V4.1-Flash}}  & DSparse & \textbf{3.08}/2.52 & \textbf{4.08}/\textbf{3.11} & \textbf{3.61}/\textbf{2.92} & \textbf{3.41}/\textbf{2.74} & \textbf{4.67}/\textbf{4.19} & \textbf{2.87}/\textbf{2.72} & \textbf{3.57}/\textbf{2.84} & \textbf{3.58}/\textbf{3.15} & \textbf{3.57}/\textbf{2.99} \\
\bottomrule\end{tabular*}
\end{table}
\begin{table}[!htbp]\centering\footnotesize
\caption{Decode / end-to-end throughput relative to autoregressive decoding on the same GPUs at concurrency one ($\tau=0$). Group and overall speedups are arithmetic means across benchmarks. We compute relative gains from the unrounded means. Bold marks the highest unrounded speedup within each target and metric.}
\label{tab:long-tps}
\setlength{\tabcolsep}{1.5pt}
\begin{tabular*}{\textwidth}{@{\extracolsep{\fill}}llrrrrrrrrr@{}}\toprule
 & & \multicolumn{3}{c}{Long context} & \multicolumn{3}{c}{Agentic} & \multicolumn{2}{c}{Group average} & \multicolumn{1}{c}{Overall} \\
\cmidrule(lr){3-5}\cmidrule(lr){6-8}\cmidrule(lr){9-10}\cmidrule(l){11-11}
Target & Drafter & \shortstack{LongSpec\\32K} & \shortstack{CodeSpan\\64K} & \shortstack{LSWE\\128K} & SWE & ALB & MemAgent & Long & Agentic & All \\
\midrule
 & DSpark & 2.48/2.09 & 3.52/2.56 & 2.39/1.40 & 2.70/2.00 & 2.61/1.44 & 2.24/1.26 & 2.80/2.01 & 2.52/1.57 & 2.66/1.79 \\
 & DFlash~2 & 2.55/2.12 & 3.60/2.59 & 2.47/1.42 & 2.81/2.06 & 2.68/1.45 & 2.24/1.27 & 2.87/2.04 & 2.58/1.59 & 2.73/1.82 \\
\rowcolor{dsrow} \cellcolor{white}\multirow{-3}{*}{Qwen3.5-9B}  & DSparse & \textbf{2.64}/\textbf{2.18} & \textbf{3.92}/\textbf{2.73} & \textbf{2.79}/\textbf{1.44} & \textbf{3.12}/\textbf{2.20} & \textbf{3.70}/\textbf{1.56} & \textbf{2.31}/\textbf{1.27} & \textbf{3.12}/\textbf{2.12} & \textbf{3.04}/\textbf{1.68} & \textbf{3.08}/\textbf{1.90} \\
\midrule
 & DSpark & 1.16/1.13 & 1.52/1.39 & 1.15/1.06 & 1.06/1.06 & 1.06/1.10 & 1.10/0.93 & 1.28/1.19 & 1.07/1.03 & 1.17/1.11 \\
 & DFlash~2 & 1.16/1.14 & 1.51/1.38 & 1.15/1.06 & 1.04/1.04 & 1.08/1.10 & 1.09/\textbf{0.94} & 1.28/1.19 & 1.07/1.03 & 1.17/1.11 \\
\rowcolor{dsrow} \cellcolor{white}\multirow{-3}{*}{\shortstack[l]{Kimi-Linear-\\48B-A3B}}  & DSparse & \textbf{1.29}/\textbf{1.24} & \textbf{1.95}/\textbf{1.68} & \textbf{1.28}/\textbf{1.12} & \textbf{1.17}/\textbf{1.14} & \textbf{1.59}/\textbf{1.25} & \textbf{1.11}/\textbf{0.94} & \textbf{1.51}/\textbf{1.35} & \textbf{1.29}/\textbf{1.11} & \textbf{1.40}/\textbf{1.23} \\
\midrule
 & DSpark & 1.73/1.47 & 2.12/1.52 & 1.80/\textbf{1.21} & 1.90/1.55 & 2.13/0.96 & \textbf{1.60}/1.03 & 1.88/1.40 & 1.88/1.18 & 1.88/1.29 \\
 & DFlash~2 & 1.82/1.54 & 2.13/1.53 & 1.87/1.16 & 1.89/1.58 & 2.00/1.05 & 1.57/1.03 & 1.94/1.41 & 1.82/1.22 & 1.88/1.31 \\
\rowcolor{dsrow} \cellcolor{white}\multirow{-3}{*}{\shortstack[l]{DeepSeek-\\V4.1-Flash}}  & DSparse & \textbf{1.99}/\textbf{1.63} & \textbf{2.37}/\textbf{1.59} & \textbf{2.06}/\textbf{1.21} & \textbf{2.01}/\textbf{1.62} & \textbf{2.54}/\textbf{1.11} & \textbf{1.60}/\textbf{1.06} & \textbf{2.14}/\textbf{1.47} & \textbf{2.05}/\textbf{1.26} & \textbf{2.10}/\textbf{1.37} \\
\bottomrule\end{tabular*}
\end{table}

\paragraph{Evaluation metrics.}
We compute mean acceptance length (MAT) by dividing total output tokens by total verification rounds within each benchmark. Table~\ref{tab:long-mat-verification} reports geometric means across benchmarks. To assess sensitivity to request length, we also report MAT with equal weight per request (Table~\ref{tab:long-mat}). At concurrency one, we measure decode and end-to-end speedups over autoregressive generation on identical hardware. Decode throughput excludes prefill and the first output token of each request, whereas end-to-end throughput includes both (Appendix~\ref{app:sweep}).

\subsection{Main Results}
\label{sec:exp-main}

\paragraph{Draft acceptance.}
\textsc{DSparse} achieves the highest greedy MAT on all 18 target--benchmark pairs (Table~\ref{tab:long-mat-verification}). Across the six benchmarks, the geometric mean MAT exceeds that of DFlash~2 by 15.1\% on Qwen, 21.2\% on Kimi, and 14.9\% on DeepSeek. Under target sampling ($\tau=1$), the corresponding gains range from 9.1\% to 11.7\%. When the target uses its native thinking mode, \textsc{DSparse} improves greedy per-request MAT over DFlash~2 across all six benchmarks, with geometric mean gains of 8.8\% on Qwen and 10.9\% on DeepSeek (Appendix~\ref{app:thinking}).

For all three targets, relative gains in greedy MAT are largest on AgentLongBench (30.8\%--59.3\%) and smallest on MemoryAgentBench (4.2\%--7.1\%). Remote-only matches are also more common on AgentLongBench than on MemoryAgentBench for each target (Appendix Table~\ref{tab:remoteonly}). We examine this relationship at the level of individual predictions in Section~\ref{sec:gains}.

\paragraph{Single-request throughput.}
\textsc{DSparse} achieves higher decode throughput than DFlash~2 on all 18 target--benchmark pairs (Table~\ref{tab:long-tps}). At concurrency one, its average decode speedup over autoregressive generation exceeds that of DFlash~2 by 11.5\%--19.2\%. On Kimi with AgentLongBench, greedy MAT rises from 3.06 to 4.88 and decode speedup from $1.08\times$ to $1.59\times$. Including prefill narrows the advantage, with end-to-end speedup rising from $1.10\times$ to $1.25\times$.

\subsection{Serving Scalability}
\label{sec:scaling}

\begin{figure}[!htbp]
\centering
\includegraphics[width=\textwidth]{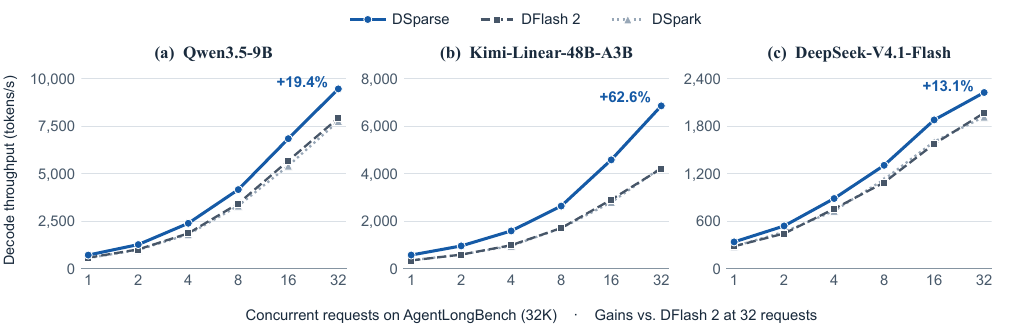}
\caption{Aggregate decode throughput on AgentLongBench under native greedy decoding. Labels show the gain over DFlash~2 at 32 concurrent requests. Each panel uses a fixed GPU allocation and its own vertical scale.}
\label{fig:concurrency}
\end{figure}

We measure aggregate decode throughput at 1 to 32 concurrent requests, counting only full decode rounds at the specified concurrency. GPU allocations remain fixed throughout each sweep at four H100s for Qwen and Kimi and eight for DeepSeek. We use AgentLongBench at 32K and both CodeSpan and LongSWE-Bench at 64K. For comparison, Tables~\ref{tab:long-mat-verification} and~\ref{tab:long-tps} use LongSWE-Bench at 128K.

\textsc{DSparse} achieves the highest throughput across all 54 combinations of target, workload, and concurrency (Figures~\ref{fig:concurrency} and~\ref{fig:concurrency-all}). At 32 concurrent requests, throughput gains over DFlash~2 range from 2.2\% on Qwen with CodeSpan to 62.6\% on Kimi with AgentLongBench.

At this concurrency, all three targets show the largest gains in both acceptance and throughput on AgentLongBench (Figure~\ref{fig:concurrency}). On Qwen, this is also the workload with the highest share of remote-only matches among the three workloads in the sweep (Figure~\ref{fig:motivation}(a)).

\subsection{Ablation Studies}
\label{sec:ablations}

We vary retrieval head selection and key placement for Qwen3.5-9B. We train each variant on the same 100,000 examples for six epochs and evaluate all 434 requests across six benchmarks (Section~\ref{sec:setup}).

\begin{table}[!htbp]
\centering\footnotesize
\caption{Ablations on Qwen3.5-9B (TP4, concurrency one). We report the geometric mean of MAT per verification round across the six benchmarks in Table~\ref{tab:long-mat-verification}. $^{\dagger}$The window-front variant also removes duplicate retrieval positions.}
\label{tab:ablation-mechanism}
\begin{tabular}{llr}\toprule
Retrieval & Key placement & MAT $\uparrow$ \\ \midrule
None (DFlash~2) & --- & 3.766 \\
Pooled (64 heads) & Draft slots & 4.311 \\
Selected (4 heads) & Window front$^{\dagger}$ & 4.309 \\
\rowcolor{dsrow}Selected (4 heads) & Draft slots & \textbf{4.353} \\
\bottomrule\end{tabular}
\end{table}

All retrieval variants in Table~\ref{tab:ablation-mechanism} outperform the window-only baseline, increasing MAT from 3.766 to between 4.309 and 4.353. Appendix~\ref{app:placement} reports a MAT of 4.201 for a variant that retains the original rotary positions and filters sources.

\paragraph{Head selection.}
With slot-aligned keys, selecting four heads by continuation hit rate yields slightly higher MAT than pooling attention across 64 heads (4.353 vs.\ 4.311) while requiring only one-sixteenth as many query--key comparisons for retrieval. This finding is consistent with the continuation hit rates in Section~\ref{sec:mot-heads}.

\paragraph{Key placement.}
Slot alignment preserves within-span offsets regardless of source distance (Eq.~\ref{eq:align}). It yields higher MAT than placing keys immediately before the local window (4.353 vs.\ 4.309). Because the window-front variant also removes duplicate positions without replacement, the comparison reflects the combined effect of placement and deduplication.

We next examine which predictions benefit from retrieval and how the drafter uses the retrieved information.

\begin{figure}[!htbp]
\centering
\includegraphics[width=\textwidth]{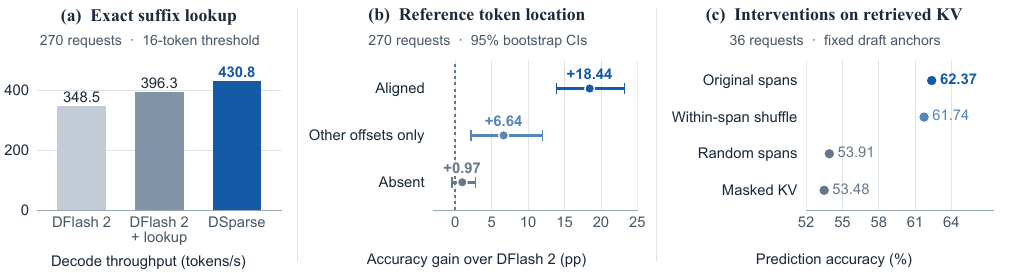}
\caption{Retrieval and draft prediction on Qwen3.5-9B.
(a) Single-request decode throughput on 270 agentic requests for DFlash~2, DFlash~2 augmented with exact suffix lookup, and \textsc{DSparse}.
(b) Accuracy gain over DFlash~2 at 95,703 shared prediction slots, grouped by where the reference token occurs in the retrieved spans. Intervals are paired 95\% bootstrap intervals over requests.
(c) Absolute prediction accuracy under interventions on retrieved KV. We hold \textsc{DSparse} weights and 4,270 anchors fixed across conditions on a subset~of~36~requests.}
\label{fig:mechanism}
\end{figure}

\section{Mechanism Analysis}
\label{sec:mechanism}

Correcting an early error can lengthen the accepted prefix without improving later predictions. We therefore score each slot against the greedy target token even after an error. In a separate Qwen3.5-9B run (one H100 per replica), we compare DFlash~2 and \textsc{DSparse} at identical prefixes across 270 agentic requests, yielding 95,703 slots at 13,804 shared anchors.

\subsection{Where Does Retrieval Help?}
\label{sec:gains}

\begin{table}[!htbp]
\centering\footnotesize
\caption{Prediction accuracy (\%) at shared anchors, grouped by the location of matching eight-token passages. Share is the fraction of the 95,703 slots in each group. We compute gains in percentage points (pp) before rounding.}
\label{tab:shared}
\setlength{\tabcolsep}{3pt}
\begin{tabular}{lrrrr}\toprule
Match location & Share & DFlash~2 & DSparse & $\Delta$ (pp) \\ \midrule
Local only & 13.2\% & 85.25 & 86.72 & $+1.47$ \\
\rowcolor{dsrow}Remote only & 15.3\% & 43.30 & 78.71 & $\mathbf{+35.41}$ \\
Both & 5.2\% & 83.74 & 86.82 & $+3.08$ \\
Neither & 66.3\% & 40.78 & 45.34 & $+4.56$ \\ \midrule
Overall & 100\% & 49.27 & 58.06 & $+8.80$ \\ \bottomrule
\end{tabular}
\end{table}

To test whether retrieval helps most when matching text lies beyond the window, we group predictions by the location of matching eight-token spans in the prefix (Section~\ref{sec:mot-gap}).

With a local match, DFlash~2 already exceeds 83\% accuracy (Table~\ref{tab:shared}). With only remote matches, \textsc{DSparse} raises accuracy from 43.30\% to 78.71\%. These slots account for just 15.3\% of predictions but approximately 62\% of the net gain in correct predictions.

\subsection{Can Exact Suffix Lookup Recover the Same Information?}
\label{sec:lookup}

The gains on recurring text suggest a simpler alternative. We index the prompt and committed output for exact suffix lookup. If the longest matching suffix spans at least 16 tokens, the hybrid copies up to seven tokens following the match. Otherwise it runs DFlash~2. We chose the threshold on LongSpec, separately from the agentic evaluation.

On the 270 requests, lookup raises decode throughput from 348.5 to 396.3 tokens/s (Figure~\ref{fig:mechanism}(a)). \textsc{DSparse} reaches 430.8 tokens/s, exceeding the hybrid by 8.7\% and the best hybrid across nine thresholds by 8.3\% (Appendix Table~\ref{tab:suffixonline}).

At shared anchors, 84.9\% of prediction slots lack a qualifying suffix match. Even on these slots, where the hybrid falls back to DFlash~2, \textsc{DSparse} raises accuracy from 45.49\% to 51.96\%.

\subsection{How Does the Drafter Use Retrieved KV?}
\label{sec:use-kv}

\paragraph{Reference token location.}
Does the drafter benefit most when the reference token appears at the corresponding offset in a retrieved span? For slot $k$, accuracy improves by 18.44 percentage points when the reference token occurs at offset $k$ in at least one span, and by 6.64 points when it occurs only at other offsets (Figure~\ref{fig:mechanism}(b)).

When the token is absent, the estimated gain is inconclusive ($+0.97$ points, 95\% CI $[-0.45,2.75]$). Yet \textsc{DSparse} accepts 894 more proposals in this group because earlier improvements allow verification to reach later slots (Appendix Table~\ref{tab:reach}).

\paragraph{Interventions on retrieved spans.}
An aligned match may simply indicate that the head found a relevant span. We test how much accuracy depends on which spans the heads select and on the order of entries within each span (Appendix~\ref{app:span-interventions}).

We first shuffle KV pairs within each selected span and reapply RoPE at their new offsets. Accuracy falls from 62.37\% to 61.74\% (Figure~\ref{fig:mechanism}(c)). Each KV pair may still encode cues to its original position. In separate online runs, mean per-request MAT changes by $-0.016$ (95\% CI $[-0.069,0.035]$).

In a separate intervention, we replace the selected spans with random spans matched for visible length and distance bin. Accuracy falls to 53.91\%, close to the 53.48\% obtained by masking retrieved KV entirely.

Shuffling the entries within each span leaves most of the accuracy gain intact. Replacing the spans removes nearly all of it.

\section{Related Work}
\label{sec:related}

\paragraph{Conditioning speculative drafters.}
EAGLE-3 fuses features from several target layers to predict tokens autoregressively~\citep{li2025eagle3}. DFlash and DFlash~2 predict a block in parallel~\citep{chen2026dflash,inco2026dflash2}. To model dependencies among proposals, DSpark adds a sequential module~\citep{cheng2026dspark}. We retain the DFlash~2 backbone and selector and study which parts of the prefix to expose to the drafter.

\paragraph{Long-context drafting.}
LongSpec combines local self-attention with cross-attention to the target cache~\citep{yang-etal-2026-longspec}. H-Spec pairs target KV reuse with the latest hidden state~\citep{jiang2026hspec}, while LongSpark extracts fixed-size views during verification~\citep{he2026longspark}. HiDraft uses target attention to select distant pages from the drafter's own KV cache~\citep{chen2026hidraft}. DFly2 reuses positions selected by the target's native sparse indexer~\citep{liu2026dfly2}. \textsc{DSparse} scores the prefix with four target heads and retrieves contiguous spans directly from the target cache without requiring a native indexer. Appendix~\ref{app:native-indexer} compares our approach with reusing DeepSeek's native indexer at the same 32-entry budget.

\paragraph{Retrieval heads.}
Attention sinks, accumulated attention and recent queries guide KV retention in StreamingLLM, H$_2$O and SnapKV, respectively~\citep{xiao2023streamingllm,zhang2023h2o,li2024snapkv}. Some heads specialize in retrieving distant tokens~\citep{wu2025retrievalhead}, which RazorAttention exploits to allocate cache capacity~\citep{tang2025razorattention}. For parallel drafting, we select heads by how often the tokens following their attention peaks match the upcoming continuation.

\paragraph{Retrieval-based proposals.}
REST retrieves candidate tokens from a datastore~\citep{he2024rest}. SuffixDecoding matches repeated sequences in prompts and past outputs~\citep{oliaro2025suffixdecoding}, and DraftBridge uses draft prefixes to retrieve continuations for a shared proposal tree~\citep{lee2026draftbridge}. All three methods use retrieved tokens to construct proposals. \textsc{DSparse} retrieves KV representations to condition a neural drafter, which can benefit even when exact suffix lookup fails.

\section{Conclusion}
\label{sec:conclusion}

A local window limits the cost of parallel drafting but can exclude earlier passages that recur in the output. We found that a few target attention heads can locate matching continuations before drafting begins. \textsc{DSparse} uses these heads to retrieve contiguous spans from the target's KV cache, giving each draft layer access to distant context through at most 32 additional entries per round. Across all 18 target--benchmark pairs, \textsc{DSparse} improves greedy MAT and single-request decode throughput over DFlash~2. On Qwen3.5-9B, accuracy improves most when matching passages occur only beyond the local window. The gains extend to prefixes where exact suffix lookup finds no match of the required length.

\clearpage
\appendix
\setlength{\parskip}{3pt plus 1pt}
\titlespacing*{\subsection}{0pt}{1.4ex plus .4ex minus .2ex}{.65ex plus .2ex}
\titlespacing*{\paragraph}{0pt}{1.4ex plus .4ex minus .2ex}{1em}
\captionsetup[table]{skip=3pt}

\setlength{\textfloatsep}{10pt plus 2pt minus 2pt}
\setlength{\intextsep}{6pt plus 2pt minus 2pt}
\setlength{\floatsep}{6pt plus 2pt minus 2pt}

\section{Experimental Details}
\label{app:online800}
\paragraph{Evaluation sets.}
We use the CodeSpan and LongSWE-Bench splits of \citet{liu2026dfly2}. For LongSpec, we take the first 11 code files, 11 arXiv papers and 10 book excerpts in corpus order with at least 32,768 tokens for every target. We use the same prompts across drafters for each target.

\begin{table}[!htbp]\centering\footnotesize
\caption{Benchmark composition for Table~\ref{tab:long-tps} (434 requests per target). For MAT and thinking, DeepSeek omits one AgentLongBench input that exceeds the context limit after reserving 2,048 output tokens. Actual lengths vary with tokenization and chat templates. Dashes denote variable lengths.}
\label{tab:benchmarks}
\begin{tabular}{llrr}\toprule
Category & Benchmark & Nominal length & Requests \\\midrule
Long context & LongSpec & 32K & 32\\
 & CodeSpan & 64K & 32\\
 & LongSWE-Bench & 128K & 100\\\midrule
Agentic & SWE-bench Verified & --- & 60\\
 & AgentLongBench & --- & 120\\
 & MemoryAgentBench & --- & 90\\\bottomrule
\end{tabular}\end{table}

\paragraph{Matched drafters.}
All three drafters share dimensions and use dense feed-forward layers for each target (Table~\ref{tab:w8-serving}). \textsc{DSparse} gathers entries from the target's KV cache on Qwen and its latent cache on Kimi and DeepSeek.

\begin{table}[!htbp]
\centering\footnotesize
\setlength{\tabcolsep}{5pt}
\caption{Drafter dimensions and H100s per replica. Depth gives target / draft layers. Head counts refer to draft queries.}
\label{tab:w8-serving}
\begin{tabular}{@{}lrrrrrrr@{}}
\toprule
Target & Standalone TP & Sweep TP & Depth & Hidden & FFN & Heads & Window \\
\midrule
Qwen3.5-9B           & 1 & 4 & 32 / 6 & 4,096 & 12,288 & 16 & 2,048 \\
Kimi-Linear-48B-A3B  & 2 & 4 & 27 / 5 & 2,304 &  9,216 & 32 & 2,048 \\
DeepSeek-V4.1-Flash  & 8 & 8 & 40 / 3 & 5,120 & 13,824 & 64 &   128 \\
\bottomrule
\end{tabular}
\end{table}

\begin{table}[!htbp]\centering\footnotesize
\caption{Training settings and offline head selection.}
\label{tab:train-settings}
\begin{tabular*}{0.94\linewidth}{@{\extracolsep{\fill}}lccc@{}}\toprule
{\sffamily Shared settings} & \multicolumn{3}{l@{}}{{\sffamily Value}}\\\midrule
Training data & \multicolumn{3}{l@{}}{Open-PerfectBlend ($\sim$800k target rollouts per model)}\\
Training schedule & \multicolumn{3}{l@{}}{6 epochs, 8 slots per block, global batch size 64}\\
Optimizer & \multicolumn{3}{l@{}}{AdamW ($\beta_1=0.9$, $\beta_2=0.999$), no weight decay, gradient clipping at 1.0}\\
Learning rate & \multicolumn{3}{l@{}}{4\% linear warmup to $6\times10^{-4}$, then cosine decay to zero}\\\midrule
{\sffamily Target-specific settings} & {\sffamily Qwen} & {\sffamily Kimi} & {\sffamily DeepSeek}\\\midrule
Training steps & 72,756 & 71,910 & 72,336\\
Sequence length limit & 8,192 & 8,192 & 8,191\\
Head selection data & LongBench, RULER 8K & LongBench, RULER 16K & Open-PerfectBlend\\
Selection sequences & 199 & 346$^{\dagger}$ & 320\\\bottomrule
\end{tabular*}\par
\begin{minipage}{0.94\linewidth}\small
$^{\dagger}$The 346 sequences reproduce Kimi's head set. The original subset is unknown (Appendix~\ref{app:retrieval-heads}).
\end{minipage}
\end{table}

\paragraph{Training objectives.}
DFlash~2 and \textsc{DSparse} minimize full-vocabulary cross-entropy and add selector cross-entropy when the reference token ranks among the top 16 candidates. DSpark combines cross-entropy and the $L_1$ distance between draft and target distributions with weights 0.1 and 0.9, respectively. Its confidence head minimizes binary cross-entropy against $1-L_1/2$ with the target detached. We exclude the anchor and weight prediction slot $s\in\{1,\ldots,7\}$ by $\exp(-(s-1)/7)$, normalizing over valid slots.

\begin{table}[!htbp]\centering\footnotesize
\caption{Zero-based retrieval heads (layer, head) and target layers supplying the retrieved entries in draft-layer order.}
\label{tab:layer-map}
\begin{tabular}{llr l}\toprule
Target & Four retrieval heads & Draft layers & Paired target layers\\\midrule
Qwen & $(27,13), (15,13), (3,13), (31,2)$ & 6 & 11, 15, 19, 23, 27, 31\\
Kimi & $(19,14), (23,17), (19,23), (15,29)$ & 5 & 3, 7, 15, 19, 23\\
DeepSeek & $(22,25), (21,20), (20,21), (22,31)$ & 3 & 20, 20, 20\\\bottomrule
\end{tabular}\end{table}

\paragraph{Acceptance.}
For the main MAT comparison, we use deterministic inference on four H100s for Qwen and Kimi and native inference on eight for DeepSeek. DFlash~2 and \textsc{DSparse} produce identical greedy outputs on 433 of 434 Qwen requests, all 434 Kimi requests and 116 of 433 DeepSeek requests. The DeepSeek comparison thus also reflects differences in generated text.

\FloatBarrier\section{Additional Evaluation Results}
\paragraph{Per-request acceptance.}
We average $n_i/v_i$ over requests with at least one verification round under every method. Tables~\ref{tab:long-mat-verification} and~\ref{tab:ablation-mechanism} instead report $\sum_i n_i/\sum_i v_i$, where $n_i$ includes the first token from prefill and $v_i$ counts verification rounds. The thinking experiments and the native indexer comparison (Appendix~\ref{app:native-indexer}) also weight requests equally. With equal weight per request, \textsc{DSparse} still achieves the highest average MAT for all three targets at both temperatures.

\begin{table}[!htbp]\centering\small
\caption{Geometric mean of per-request MAT across six benchmarks at concurrency one. Each pair reports $\tau=0$ / $\tau=1$.}
\label{tab:long-mat}
\begin{tabular}{lrrr}\toprule
Target & DSpark & DFlash~2 & DSparse\\\midrule
Qwen & 4.22 / 3.44 & 4.26 / 3.36 & \textbf{4.77} / \textbf{3.72} \\
Kimi & 3.56 / 2.72 & 3.54 / 2.75 & \textbf{4.12} / \textbf{3.14} \\
DeepSeek & 3.20 / 2.94 & 3.21 / 2.87 & \textbf{3.60} / \textbf{3.18} \\\bottomrule
\end{tabular}\end{table}
\subsection{Draft Acceptance with Thinking Enabled}
\label{app:thinking}
We use each target's native thinking template (Table~\ref{tab:thinking-acceptance}). Reasoning tokens count toward the 2,048-token limit, and we retain partial traces at the cap. All three drafters train for six epochs and propose greedily.

\begin{table}[!htbp]\centering\small
\caption{Per-request MAT with thinking enabled at concurrency one. Pairs report $\tau=0$ / $\tau=1$. The number of paired requests is the same at both temperatures.}
\label{tab:thinking-acceptance}
\begin{tabular}{llrrrr}\toprule
Target & Benchmark & Requests & DSpark & DFlash~2 & DSparse\\\midrule
Qwen3.5-9B & LongSpec 32K & 32 & \textbf{4.12}/\textbf{3.00} & 3.99/2.93 & 4.07/2.95 \\
 & CodeSpan 64K & 32 & \textbf{4.46}/\textbf{3.20} & 4.19/3.05 & 4.33/3.01 \\
 & LongSWE-Bench 128K & 100 & 4.34/3.24 & 4.10/3.03 & \textbf{4.52}/\textbf{3.42} \\
 & SWE-bench Verified & 60 & 4.10/3.06 & 4.00/2.98 & \textbf{4.31}/\textbf{3.10} \\
 & AgentLongBench & 120 & 5.18/4.20 & 4.99/4.14 & \textbf{6.15}/\textbf{4.66} \\
 & MemoryAgentBench & 90 & 4.91/3.48 & 4.66/3.39 & \textbf{5.01}/\textbf{3.54} \\
\midrule
DeepSeek-V4.1-Flash & LongSpec 32K & 32 & 2.81/2.45 & 2.77/2.42 & \textbf{3.02}/\textbf{2.59} \\
 & CodeSpan 64K & 32 & 3.59/2.98 & 3.53/3.01 & \textbf{4.13}/\textbf{3.57} \\
 & LongSWE-Bench 128K & 100 & 3.13/2.65 & 3.08/2.67 & \textbf{3.37}/\textbf{2.87} \\
 & SWE-bench Verified & 60 & 3.18/2.82 & 3.14/2.71 & \textbf{3.49}/\textbf{2.93} \\
 & AgentLongBench & 119 & 4.12/3.81 & 4.04/3.67 & \textbf{4.55}/\textbf{4.08} \\
 & MemoryAgentBench & 90 & 3.04/2.70 & 2.95/2.68 & \textbf{3.15}/\textbf{2.82} \\
\bottomrule\end{tabular}\end{table}

Qwen uses deterministic inference on one H100. DeepSeek uses native inference on eight H100s with reasoning effort 75 during data generation and evaluation.
\subsection{Short Prompts}
We evaluate 40 prompts each from GSM8K, MATH-500, HumanEval, MBPP, LiveCodeBench, MT-Bench and Alpaca with greedy decoding and a 2,048-token output cap. Despite slightly higher MAT, \textsc{DSparse} decodes more slowly than DFlash~2 on all three targets (Table~\ref{tab:short}). Compared with DFlash~2, the mean round time increases from 9.81 to 9.95\,ms on Qwen and from 7.43 to 7.52\,ms on Kimi. On DeepSeek, all three methods produce identical outputs on 27 of 280 prompts.

\begin{table}[!htbp]\centering\small
\caption{Short prompts at concurrency one with the standalone GPU allocations in Table~\ref{tab:w8-serving}. Each cell reports per-request MAT / aggregate decode tokens per second over 280 requests.}
\label{tab:short}
\begin{tabular}{lrrr}\toprule
Target & DSpark & DFlash~2 & DSparse\\\midrule
Qwen & \textbf{5.36} / 457 & 5.25 / \textbf{461} & 5.27 / 455 \\
Kimi & \textbf{4.75} / \textbf{556} & 4.68 / 546 & 4.69 / 540 \\
DeepSeek & 4.65 / 413 & 4.68 / \textbf{424} & \textbf{4.75} / 414 \\\bottomrule
\end{tabular}\end{table}

\clearpage\section{Serving Performance and Retrieval Cost}
\subsection{Throughput and Concurrency}\label{app:sweep}
\paragraph{Throughput measurements.}
Standalone speedups use autoregressive decoding on the same prompts and GPUs. We divide output tokens after the first by total decode time. End-to-end throughput counts all output tokens and includes prefill in client elapsed time. The sweep instead fixes the GPU allocation for each target even at concurrency one (Table~\ref{tab:w8-serving}). We count tokens and elapsed time only in full decode rounds with exactly $C$ active requests, excluding prefill and first tokens. For the sweep, we measure acceptance as the mean number of tokens committed per active request in these rounds.

\paragraph{Concurrent serving.}
We use native greedy decoding, disable prefix reuse and refill vacant slots from the same ordered queue for each method. AgentLongBench uses one pass over 256 prompts at 32K. At 64K we use one to three passes over each queue (32 CodeSpan prompts repeated twice per pass and 100 LongSWE-Bench prompts per pass) to sustain concurrency. Batching can change outputs and verification boundaries. We match hardware, verification width and timing boundaries across drafters. In the Qwen sweep we apply the same batch-dependent kernel policy, exclude warmup and time each round through GPU completion on the slowest rank.

\begin{figure}[!htbp]\centering
\begingroup
\offinterlineskip
\hbox{\includegraphics[width=\textwidth,trim=0 364bp 0 0,clip]{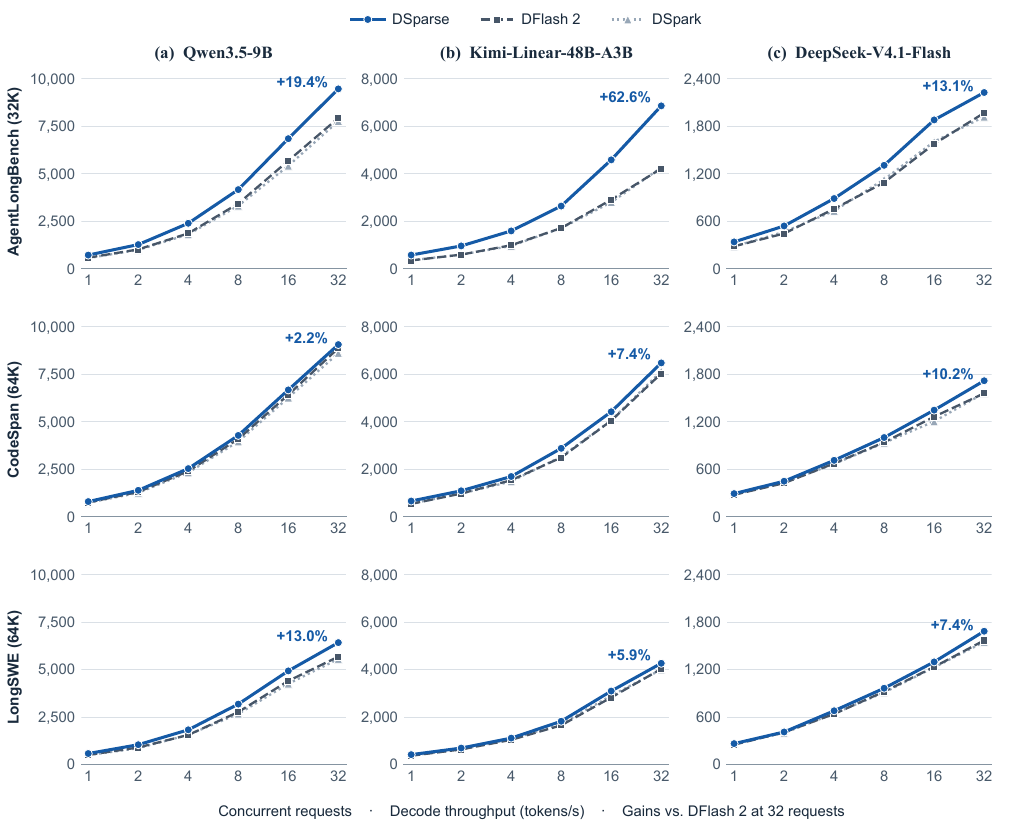}}
\hbox{\includegraphics[width=\textwidth,trim=0 0 0 151bp,clip]{figures/concurrency-all.pdf}}
\endgroup
\caption{Full-round decode throughput on CodeSpan and LongSWE-Bench at 64K under native greedy decoding. Figure~\ref{fig:concurrency} shows AgentLongBench at 32K. Each column shares a vertical scale across workloads. Labels show gains over DFlash~2 at 32 requests, computed from unrounded rates.}
\label{fig:concurrency-all}
\end{figure}
\FloatBarrier\subsection{Retrieval Cost by Prompt Length}
\label{app:latency}
We truncate three LongSWE-Bench prompts to five lengths and run Qwen on one H100 at concurrency one with greedy decoding and a 512-token cap. Both methods produce identical outputs on all 15 inputs. As context grows from 2K to 128K, scoring time increases from 11.44 to 288.93\,$\mu$s per round, while gathering takes less than 19\,$\mu$s at every length (Table~\ref{tab:latency-breakdown}).

\begin{table}[!htbp]\centering\small
\caption{Time per round. Synchronized stage times are weighted by verification rounds and report DFlash~2 / \textsc{DSparse} in milliseconds. Score and gather are GPU kernel times from a separate profile of \textsc{DSparse} on one prompt per length (seven rounds at 2K and eight at each other length). They cannot be added to the stage times.}
\label{tab:latency-breakdown}
\begin{tabular}{lrrrrr}\toprule
Length & Draft (ms) & Verify (ms) & Postprocess (ms) & Score ($\mu$s) & Gather ($\mu$s)\\\midrule
2K & 3.878 / 3.893 & 7.384 / 7.400 & 1.282 / 1.426 & 11.44 & 18.61 \\
8K & 3.877 / 3.879 & 7.465 / 7.462 & 1.278 / 1.441 & 25.07 & 18.87 \\
32K & 3.884 / 3.914 & 7.756 / 7.769 & 1.337 / 1.446 & 79.40 & 18.75 \\
64K & 3.835 / 3.867 & 8.112 / 8.113 & 1.245 / 1.408 & 149.45 & 18.75 \\
128K & 3.802 / 3.842 & 8.808 / 8.826 & 1.243 / 1.501 & 288.93 & 18.71 \\\bottomrule
\end{tabular}\end{table}

\FloatBarrier\section{Additional Ablations}
\label{app:ablations}
\subsection{Key Placement and Source Filtering}\label{app:placement}
At each anchor, the four selected heads retrieve up to four spans of eight entries each. \textsc{DSparse} aligns each span to the draft slots and retains all valid entries, including repeated positions and sources inside the local window. The window-front variant keeps local sources but retains only the first occurrence of each absolute source position across the four spans. It orders the remaining entries by source position and assigns them rotary positions immediately before the local window, clamping negative positions to zero. The original-position variant first excludes entries inside the local window, then removes duplicates in the same way and preserves the original rotary positions.

Both filtered variants mask unused slots without replacement, so the number of visible entries can differ despite the common 32-slot budget. We evaluate all three variants on the same 434 requests as in Table~\ref{tab:ablation-mechanism}.

\subsection{Comparison with the Native DeepSeek Indexer}
\label{app:native-indexer}
At a fixed budget of 32 entries, \textsc{DSparse} improves per-request MAT by 5.87\% and decode throughput by 6.11\% over the native indexer (Table~\ref{tab:deepseek-indexer-ablation}). The methods differ in source selection, key placement and filtering, so this comparison measures their combined effect.

\begin{table}[!htbp]\centering\small
\caption{DeepSeek at concurrency one on eight H100s with greedy decoding. All drafters train for six epochs on the same 100k examples. The last two columns restrict evaluation to identical outputs and stopping reasons across all three methods.}
\label{tab:deepseek-indexer-ablation}
\begin{tabular}{@{}lllrrrr@{}}\toprule
& & & \multicolumn{2}{c}{All 1,565 prompts} & \multicolumn{2}{c}{Same output (257)}\\
\cmidrule(lr){4-5}\cmidrule(l){6-7}
Method & Retrieved sources & Key positions & MAT & Decode tok/s & MAT & Decode tok/s \\\midrule
DFlash~2 & None & --- & 3.244 & 304.22 & 3.444 & 350.05 \\
Native indexer & Top 32 & Original positions & 3.359 & 297.66 & 3.419 & 347.02 \\
DSparse & Four spans & Draft slots & \textbf{3.556} & \textbf{315.85} & \textbf{3.880} & \textbf{423.63} \\
\bottomrule\end{tabular}\end{table}

\FloatBarrier\section{Supplementary Mechanism Analysis}
\label{app:diagnostics}
\subsection{Retrieval Heads and Window Coverage}
\label{app:retrieval-heads}
For Qwen, we average the hit rates (Eq.~\ref{eq:hitrate}) with equal weight on LongBench and RULER~\citep{bai2024longbench,hsieh2024ruler} and take the four highest scores among 128 heads. The selection set contains 7,133 anchors from 199 sequences. One RULER input overlaps with the evaluation set (eight evaluation anchors). Removing its entire shard from selection leaves the same four heads in the same order.

For Kimi, the probe considers the four highest-scoring positions at each anchor and takes the first with index $j>2$. We rank the 224 query heads by continuation hit rate separately on LongBench v1 and RULER 16K. Exactly four heads rank in the top eight on both datasets, matching the four heads in the checkpoint (Table~\ref{tab:layer-map}). We reproduce this intersection using 5,223 anchors from 174 LongBench and 172 RULER sequences.

DeepSeek's probe ranks 1,280 query heads in layers 20--39 on 320 Open-PerfectBlend sequences. For each query at $t$, it finds the highest-scoring position $3\leq j<t$. Among peaks with $t-j>128$, it measures how often $x_{j+1}=x_{t+1}$. For $t=a-1$, the reference token is therefore $x_a$, one token earlier than in Eq.~\ref{eq:hitrate}.

For Figure~\ref{fig:motivation}(b,c), we compute per-head and joint hits in separate forward passes. Of 166 Qwen evaluation requests, 154 have at least eight output tokens and at most 40,000 tokens in total. We evaluate one-token and four-token continuation hits at 23,781 and 23,319 eligible anchors, respectively (Section~\ref{sec:mot-heads}). A four-token hit requires a single source to match all four tokens. In a second analysis of 5,478 anchors from 92 agentic requests, the selected heads rank first, second, fourth and ninth. At least one hits at 64.46\% of anchors.

We apply the eight-token matching rule in Section~\ref{sec:mot-gap} to fixed DFlash~2 generation traces and weight each output token equally. Table~\ref{tab:remoteonly} uses the actual window for each drafter.

\begin{table}[!htbp]\centering\small
\caption{Percentage of output tokens with only remote matches, using each drafter's local window.}
\label{tab:remoteonly}
\begin{tabular}{@{}lrrrrrrr@{}}\toprule
Target & Window & SWE & ALB & MemAgent & CodeSpan & LSWE & LongSpec \\\midrule
Qwen & 2,048 & 21.32 & 28.32 & 4.09 & 12.51 & 22.83 & 10.75 \\
Kimi & 2,048 & 12.57 & 23.88 & 5.82 & 18.37 & 11.61 & 11.44 \\
DeepSeek & 128 & 24.37 & 19.00 & 12.39 & 39.80 & 36.24 & 31.17 \\\bottomrule
\end{tabular}
\end{table}

\subsection{Prediction and Acceptance at Shared Anchors}
The 270 Qwen requests in Table~\ref{tab:shared} yield identical outputs across drafters on 260 requests. On the remaining ten we compare only prefixes before divergence. We require one additional common reference token after each scored slot. Overlapping blocks can score a token more than once. Of 95,703 slots, 12,632 have only local matches, 14,645 only remote matches, 4,969 both and 63,457 neither. The contribution in Section~\ref{sec:gains} divides the net increase in correct predictions on remote-only slots by the net increase over all slots.

\paragraph{Cross-model check.}
We separately compare first proposals on identical traces (260 Qwen requests and 270 Kimi requests). At remote-only positions on SWE, acceptance rises from 74.71\% to 88.43\% for Qwen and from 65.42\% to 86.46\% for Kimi. On AgentLongBench the corresponding changes are 81.72\% to 98.44\% and 43.85\% to 94.19\%.

\paragraph{Retrieved tokens.}
Grouping the Qwen slots by retrieved content gives 37,352 aligned matches, 17,036 matches at other offsets only and 41,315 slots with no match. Table~\ref{tab:reach} separates changes in acceptance at slots both drafters reach from gains attributable to earlier predictions. The accuracy gain for other offsets in slots two through seven falls from 7.18 to 1.98 points when we exclude requests where either method reaches the output cap.

\begin{table}[!htbp]\centering\small
\caption{Changes in Qwen slot accuracy (percentage points with paired 95\% bootstrap intervals over requests) and net accepted tokens. The last two columns split the net count by whether both methods or only one passed all earlier slots. We compute differences before rounding.}
\label{tab:reach}
\begin{tabular}{@{}lrrrrr@{}}\toprule
Reference token & Accuracy change & DFlash~2 accepted & DSparse accepted & Both & One \\\midrule
Aligned & $+18.44\ [13.85,23.23]$ & 59.20\% & 83.88\% & $+2,368$ & $+6,850$ \\
Other offsets only & $+6.64\ [2.17,11.97]$ & 32.28\% & 40.37\% & $+250$ & $+1,128$ \\
Absent & $+0.97\ [-0.45,2.75]$ & 24.81\% & 26.98\% & $-21$ & $+915$ \\\bottomrule
\end{tabular}
\end{table}

\FloatBarrier\subsection{Exact Suffix Lookup}
We match the longest suffix of up to 64 tokens, breaking ties by recency. On 6,754 anchors from 32 separate LongSpec requests, a minimum match length of 16 maximizes the net increase in delivered tokens. In separate online runs on the 270 agentic requests, we test thresholds of 3, 4, 5, 6, 8, 12, 16, 24 and 32 once each. The fastest overall setting on the evaluation set is 8 (Table~\ref{tab:suffixonline}).

\begin{table}[!htbp]\centering\small
\caption{Qwen decode throughput (tokens/s) at concurrency one. The hybrid uses DFlash~2 when lookup fails. Best hybrid reports the fastest observed threshold for each row, shown in parentheses. Overall throughput divides total decode tokens by summed decode time.}
\label{tab:suffixonline}
\begin{tabular}{lrrrrr}\toprule
Workload & Requests & DFlash~2 & Hybrid (16) & Best hybrid & DSparse\\\midrule
SWE & 60 & 400.7 & 405.5 & 430.5 (4) & \textbf{444.9}\\
AgentLongBench & 120 & 337.6 & 427.5 & 427.5 (16) & \textbf{465.8}\\
MemoryAgentBench & 90 & 289.3 & 281.8 & 283.6 (8) & \textbf{298.6}\\\midrule
Overall & 270 & 348.5 & 396.3 & 397.8 (8) & \textbf{430.8}\\\bottomrule
\end{tabular}\end{table}

We distribute requests across eight single-H100 replicas, keeping each request on the same GPU across methods. Each replica serves one request at a time with proposal logging disabled. Throughput uses the sum of decode times across replicas. Outputs can differ across methods. On 255 requests with identical outputs across both drafters and all nine hybrids, \textsc{DSparse} exceeds the preselected hybrid by 12.1\%. Excluding capped outputs leaves 225 requests and a 9.1\% gain. At the shared anchors of DFlash~2 and \textsc{DSparse}, the 16-token rule falls back to DFlash~2 on 81,226 of 95,703 slots. Where copying supplies the correct token (13,511 slots), the hybrid is correct by construction and \textsc{DSparse} achieves 95.03\% accuracy.

\subsection{Interventions on Retrieved Spans}
\label{app:span-interventions}
We average random replacements and shuffles over three seeds within each request. We fix the 4,270 anchors from standard retrieval on the first 12 Qwen requests per agentic task. Random replacement preserves visible length and distance bin, retaining the source if no suitable alternative exists. It changes 89.1\% of sources. Shuffling moves 87.4\% of valid KV pairs within spans and reapplies RoPE at the new offsets. When shuffling moves an aligned match to other offsets only, accuracy falls from 90.31\% to 88.77\%.

For online verification, each ordering determines its own anchors. All 36 outputs agree across orderings. We average the three shuffle seeds within each request and bootstrap paired requests. Mean per-request MAT changes by $-0.016$ from 4.876 (95\% interval $[-0.069,0.035]$).

\section{Limitations}
\label{app:limitations}
The drafter reads at most 32 retrieved entries per layer, but locating them requires scanning the prefix with four heads. On short prompts, the improvement in acceptance can be too small to offset this cost (Table~\ref{tab:short}). We fix the heads and span length within each main experiment. How well a fixed choice transfers across domains remains open.

Our analysis of individual predictions focuses on Qwen3.5-9B. The interventions cover 36 requests, and shuffling cached entries preserves information about their original context. These experiments cannot establish how much the drafter relies on order information already encoded by the target.
\end{document}